# Inferring counterfactual traffic worlds under heterogeneous driving styles: A diverse interactive world model

Jipu Li, Shan Tian, Marco Diana, Ye Li*, Helai Huang, and Zhongbin Luo

***Abstract*—World models enable closed-loop safety testing for autonomous driving, yet many video-oriented approaches do not explicitly model endogenous multi-agent interactions and persistent driving style heterogeneity, limiting authentic interaction diversity. We propose the Diverse Interactive World Model (DIWM), which uses a Paired Recursive Architecture to concurrently evolve factual and counterfactual traffic worlds from a shared prior state. Integrating a dual-pathway spatiotemporal interaction network and a compositional style modulation and control decomposition module, DIWM maps distinct style labels into heterogeneous control adjustments while preserving factual consistency. On the Waymo Open Motion Dataset, DIWM outperforms state-of-the-art baselines in factual accuracy, interaction propagation, and false-response suppression, while more than tripling physically valid style diversity. Across held-out real maneuvers, it achieves the lowest behavioral distribution discrepancy and follower trajectory error and uniquely satisfies physical jerk bounds, eliminating false-safe avoidance illusions. In closed-loop testing, style-diverse traffic uncovers 1.7 to 2.9 times more braking planner defects than homogeneous simulation, and coupled 4D rendering and video diffusion synthesize geometry-aligned counterfactual videos without trajectory drift. Thus, DIWM provides a physically compliant foundation for safety testing and controllable driving video generation.**

## I. INTRODUCTION

WORLD models play a vital role in the closed-loop training and safety testing of autonomous driving systems by constructing highly dynamic and controllable environments [1], [2]. However, prevailing world model studies generally overlook the endogenous interaction responses of surrounding traffic participants to ego-vehicle interventions, as well as the inherent heterogeneity of driving styles [3], [4], [5]. This omission causes synthesized simulation scenarios to lack authentic interaction diversity, making it difficult for autonomous driving systems to encounter complex and varied interactive feedback during simulation training and testing, thereby compromising the safety and reliability of real-world deployment [6].

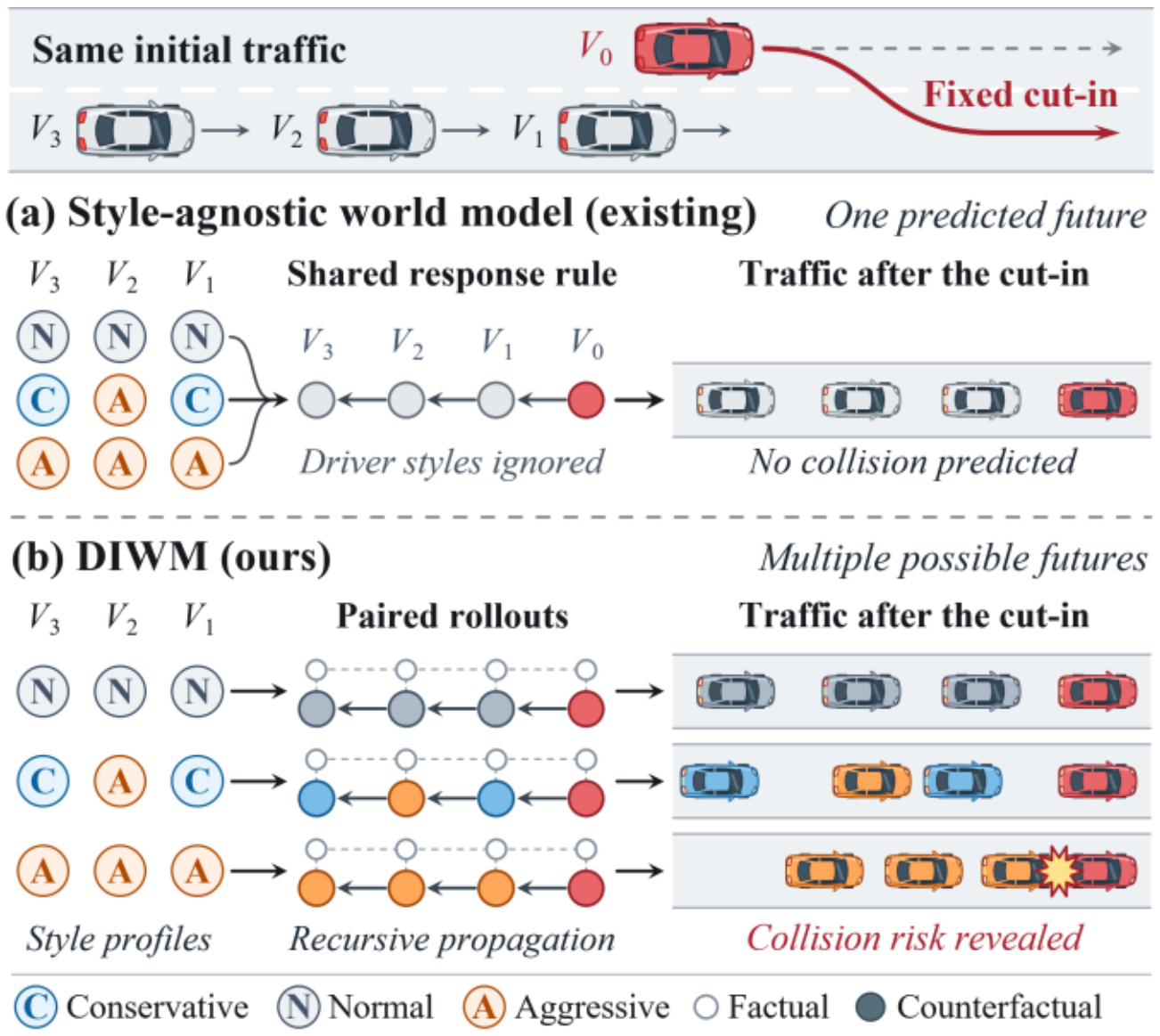

**Fig. 1.** Conceptual comparison between existing world models (a) and our proposed Diverse Interactive World Model (DIWM) (b). Facing counterfactual interactions involving a sudden cut-in by a preceding vehicle, existing methods treat all vehicles as homogeneous and perform deterministic inference solely based on each vehicle's historical state. In contrast, our method infers the final interaction outcomes under different styles.

A primary flaw in current world models lies in the distortion of interaction diversity driven by the homogeneous prediction assumption. As shown in Fig. 1, most existing world models regress future interaction behaviors using a unified function conditioned solely on current vehicle motion states, spatial positions, and scenario context [3], [4], [7]. Under this homogeneous formulation, replacing a driver with any other individual yields identical predicted interactive behavior as long as vehicle dimensions, positions, and motion trends coincide. This directly contradicts an intrinsic physical property of real-world traffic—where different human drivers exhibit vastly different interactive behaviors when facing identical

This work was sponsored by Top Ten Key Technology Research and Development Projects of Hunan Province (2025QK1003), National Natural Science Foundation of China (52472371), and the Outstanding Youth Science Foundation of Hunan Province (2025JJ20072).

Jipu Li and Marco Diana are with the Department of Environment, Land and Infrastructure Engineering, Politecnico di Torino, Torino 10129, Italy (e-mail: jipu.li@polito.it; marco.diana@polito.it).

Shan Tian, Ye Li, and Helai Huang are with the School of Traffic and Transportation Engineering, Central South University, Changsha 410075, China (e-mail: styiving@csu.edu.cn; yelicsu@csu.edu.cn; huanghelai@csu.edu.cn).

Zhongbin Luo is with the College of Computer Science, Chongqing University, Chongqing 400044, China (e-mail: luozhongbin@cmhk.com).

**Corresponding author: Ye Li.*

TABLE I
FEATURE COMPARISON OF REPRESENTATIVE VIDEO-ORIENTED DRIVING WORLD MODELS

| Study | Visual Gen. | Closed-Loop | Endog. Reactivity | Persistent Style | Paired CF | Cascade Eval. |
| --- | --- | --- | --- | --- | --- | --- |
| DriveDreamer-2 [3] | ✓ | ✗ | ✗ | ✗ | ✗ | ✗ |
| Orbis 2 [14] | ✓ | ✗ | ✗ | ✗ | ✗ | ✗ |
| PhyGenesis [15] | ✓ | ✗ | ✗ | ✗ | ✗ | ✗ |
| M4World [16] | ✓ | ✗ | ✗ | ✗ | ✗ | ✗ |
| HelloWorld [4] | ✓ | ✗ | ✗ | ✗ | ✗ | ✗ |
| Counterfactual pred. [5] | ✓ | Partial | ✗ | ✗ | Partial | ✗ |
| World Engine [2] | ✓ | ✓ | Partial | ✗ | ✗ | ✗ |
| ReWAM [6] | ✓ | ✓ | Partial | ✗ | ✗ | ✗ |
| **Ours** | ✓ | ✓ | ✓ | ✓ | ✓ | ✓ |

Note: ✓, ✗, and Partial indicate supported, unsupported or unreported, and limited scope, respectively. Partial covers short-horizon or fixed-surrounding rollouts, ego-only counterfactuals, and reactivity without persistent styles. The divider separates conditional video generators from counterfactual and reactive simulators. Endog. and CF stand for endogenous and counterfactual. Persistent Style refers to heterogeneous per-vehicle styles held across rollouts, Paired CF compares matched factual and counterfactual branches under identical interventions, and Cascade Eval. evaluates multi-agent interaction propagation.

traffic situations [8], [9]. For example, during a lane-change cut-in interaction, a conservative driver tends to decelerate and yield, a normal driver tends to maintain the current state, and an aggressive driver accelerates to block the gap [10], [11]. Neglecting such style-driven behavioral variations inevitably leads to severe distortion of interaction diversity within world models, consequently introducing a severe bottleneck for autonomous driving algorithm training and safety testing.

For world models to truly overcome current bottlenecks in autonomous driving algorithm training and safety testing, their core imperative is to endow models with an understanding of deep dynamic mechanisms of traffic flow—namely, how local interventions propagate through surrounding traffic and how individual driving styles modulate this dynamic propagation. Specifically, when an aggressive driver makes a sudden and rapid right cut-in, the rear-right vehicle exhibits a distinct behavioral response governed by its own driving style. This initial reaction subsequently cascades into the broader surrounding traffic, with its dynamic trajectory and ultimate outcome continually modulated by the diverse driving tendencies of subsequent vehicles, ultimately leading to high diversity and uncertainty in macro-level interaction outcomes.

Existing world models, however, excessively focus on reproducing single-step direct interaction responses while generally overlooking the multi-agent cascading propagation and style modulation mechanisms [2], [5], [6]. To faithfully replicate this process in simulation, world models must decouple and model direct agent-style responses alongside multi-agent propagation effects while rigorously preserving the consistency of realistic behavior under nonintervention conditions.

To address these challenges, we propose the Diverse Interactive World Model (DIWM). DIWM adopts a Paired Recursive Architecture to recursively evolve factual and counterfactual traffic worlds in parallel from a shared history. The core model comprises a Dual-Pathway Spatiotemporal Interaction Network and a Compositional Style Modulation and Control Decomposition module. The former employs separate ordinary-motion and intervention-response pathways to recursively model the spatiotemporal propagation of multi-agent interactions; the latter uses a gated scalar adapter and a paired response residual control structure to map distinct style labels into heterogeneous control adjustments, strengthening style contrast while strictly preserving factual behavior and non-intervention consistency. The resulting control commands are transformed into kinematically feasible vehicle states via a kinematically constrained executor, which subsequently drive a geometry-consistent 4D rendering and video synthesis pipeline, achieving high-fidelity decoupled generation and closed-loop verification from microscopic trajectory dynamics to high-dimensional visual observations.

The primary contributions of this paper are twofold:

We propose a Paired Recursive Architecture with a Dual-Pathway Spatiotemporal Interaction Network, which addresses the challenge of explicitly measuring and recursively propagating multi-agent interaction responses under counterfactual interventions, enabling the precise decoupling and consistency verification of direct and propagated responses without requiring future trajectories of responders during inference.

By constructing a gated scalar adapter and paired response residual control decomposition, DIWM resolves the distortion of interaction diversity in existing world models caused by homogeneous assumptions, achieving controllable and diverse style responses and propagation while preserving the accuracy of factual reasoning.

Section II positions this work relative to driving world models and controllable traffic behavior. Section III defines the paired architecture, kinematic executor, rendering interface, and staged adaptation objective. Section IV presents comparative evaluations against state-of-the-art baselines, physical compliance audits, closed-loop planner testing, counterfactual video verification, and ablation studies. Section V discusses limitations, conclusions, and future directions.

## II. LITERATURE REVIEW

### *A. Video World Models and Counterfactual Interactive Generation*

Generative driving world models primarily follow two paradigms: conditional video generation and reactive simulation [2], [6], [12]. In conditional generation, GAIA-1 and Vista synthesize action-conditioned sequences [7], [13], DriveDreamer-2 builds large language model (LLM)-derived trajectory and map conditions [3], Orbis 2 enables hierarchical ego-motion control [14], PhyGenesis enforces physical consistency [15], and M4World and HelloWorld extend object manipulation and streaming synthesis [4], [16]. In reactive simulation, World Engine [2] and ReWAM [6] couple scenario reconstruction with behavioral decision-making, while multimodal occupancy models, including DriveWorld, Copilot4D, and AutoWorld, address spatial prediction and agent motion rather than closed-loop visual generation [17], [18], [19]. However, as summarized in Table I, conditional models rely on static surrounding trajectories [3], [4], physical-only corrections [15], or ego- and object-level controls [14], [16], precluding endogenous multi-agent responses and persistent driving styles; reactive environments similarly emphasize single-step interactions or homogeneous background policies without quantifying paired mixed-style dynamics [2], [6]. Because real-world counterfactuals are unobservable and bounded by supervision design [5], this work constructs parallel factual and counterfactual branches to resolve interaction diversity distortion in policy training and safety testing.

### *B. Multi-Agent Interaction Modeling and Heterogeneous Behavior Control*

Driving style heterogeneity captures distinct driver decisions under identical traffic states, whereas interaction diversity reflects the resulting microscopic responses and macroscopic cascades [8], [10]. Explicit microscopic models, such as the Intelligent Driver Model (IDM), parameterize longitudinal dynamics [10] but struggle with nonlinear urban multi-agent interactions. Recent data-driven generators, including TrafficBots, CTG++, and Versatile Behavior Diffusion (VBD), apply recurrent networks, spatiotemporal diffusion, and behavioral priors to improve joint trajectory plausibility [8], [20], [21], [22]. Nevertheless, two limitations remain. First, prevailing generative methods target unconditional or scenario-level prediction [20], [21] without decoupling cascaded impacts along the “intervention source-responder-propagation network” pathway. Second, existing controllable formulations, such as TrafficBots’ time-invariant latent personality vectors [8], socially-controllable behavior generation (SCBG) with reward-based courtesy scores [9], and tendency-guided policy optimization (TGPO) with adversary-rationality tendencies [11], treat styles as static, isolated-agent attributes, neglecting how heterogeneity propagates and modulates across adjacent and distant agents under local counterfactual interventions.

## III. METHODOLOGY

### *A. Problem Formulation and Motivation*

In complex traffic scenarios, a local change in driving behavior, such as an aggressive lane change or abrupt braking by a designated source vehicle, can affect both the vehicle subject to the intervention and surrounding road users by altering inter-vehicle spacing, relative motion, and potential conflicts. Traffic world models that infer behavior solely from motion states and scenario context may underrepresent differences in driving style and response preferences. Under counterfactual interventions, homogeneous response assumptions can lead to overly optimistic planning, such as assuming that an adjacent vehicle will always yield, or excessively conservative decisions. To address this limitation, we propose the DIWM, which formulates joint future trajectory prediction as a recurrent process involving a factual reference world and a counterfactual world with individualized driving styles. Varying the style assignments of surrounding vehicles while holding the prescribed motion intervention fixed allows the model to represent heterogeneous responses and their spatiotemporal propagation through the scenario.

Let $\mathcal{V} = \{0,1,\ldots,N-1\}$ index the vehicles, with vehicle $i$ at step $t$ represented by $\mathbf{s}_{i,t} = \left[p_{i,t}^{x}, p_{i,t}^{y}, \psi_{i,t}, v_{i,t}, l_i, w_i\right]^{\top}$ (planar position, yaw, speed, length, and width). Given history $\mathbf{H}$, validity masks $\mathbf{B}$, and map topology $\mathcal{M}$, vehicle 0 follows prescribed factual and counterfactual trajectories $\mathbf{C}^{f} = \{\mathbf{c}_{t}^{f}\}_{t=0}^{T}$ and $\mathbf{C}^{c} = \{\mathbf{c}_{t}^{c}\}_{t=0}^{T}$, sharing $\mathbf{c}_{0}^{f} = \mathbf{c}_{0}^{c} = \mathbf{s}_{0,0}$. Each endogenous vehicle has a persistent style $z_i \in \{\text{Conservative}, \text{Normal}, \text{Aggressive}\}$, with assignment profile $\mathbf{Z} = \{z_i\}_{i=1}^{N-1}$. Here, vehicle 0 denotes the externally prescribed intervention source (which may be either the ego vehicle or a surrounding vehicle), whereas vehicles $i \in \{1,\ldots,N-1\}$ are endogenous responders.

The factual and counterfactual rollouts are $\mathbf{X}_{0:T}^{f}$ and $\mathbf{X}_{0:T}^{c}(\mathbf{Z})$, with $\mathbf{X}_{t}^{k} = \{\mathbf{s}_{i,t}^{k}\}_{i \in \mathcal{V}}$ and world index $k \in \{f,c\}$. Vehicle $i$’s intervention response is

$$\boldsymbol{\Delta}_{i,t}(Z) = \begin{bmatrix} p_{i,t}^{x,c}(Z) - p_{i,t}^{x,f} \\ p_{i,t}^{y,c}(Z) - p_{i,t}^{y,f} \\ \text{wrap}(\psi_{i,t}^{c}(Z) - \psi_{i,t}^{f}) \\ v_{i,t}^{c}(Z) - v_{i,t}^{f} \end{bmatrix} \tag{1}$$

where $\text{wrap}(\cdot)$ wraps angular differences to an interval of length $2\pi$. Style assignments modulate these responses, which propagate through recurrent interactions.

### *B. Architecture of the Diverse Interactive World Model*

As shown in Fig. 2(a), DIWM runs parallel factual and counterfactual branches from a shared scene encoder, each updated via joint state feedback. Both branches share a dual-pathway network separating ordinary motion from intervention responses (Fig. 2(b)). The factual branch outputs base control, whereas the counterfactual branch adds style-modulated paired differences to it (Fig. 2(c)). A constrained bicycle model rolls out both trajectories, and counterfactual poses condition Street Gaussians and NeoVerse for geometry-consistent video synthesis (Fig. 2(d)).

#### *1) Unified Contextual Scenario Encoding*

The scenario encoder extracts and fuses historical motion and static map information to establish identical initial memories and scenario context for the two worlds. This shared initialization prevents differences in scenario encoding from introducing discrepancies between the factual and counterfactual rollouts.

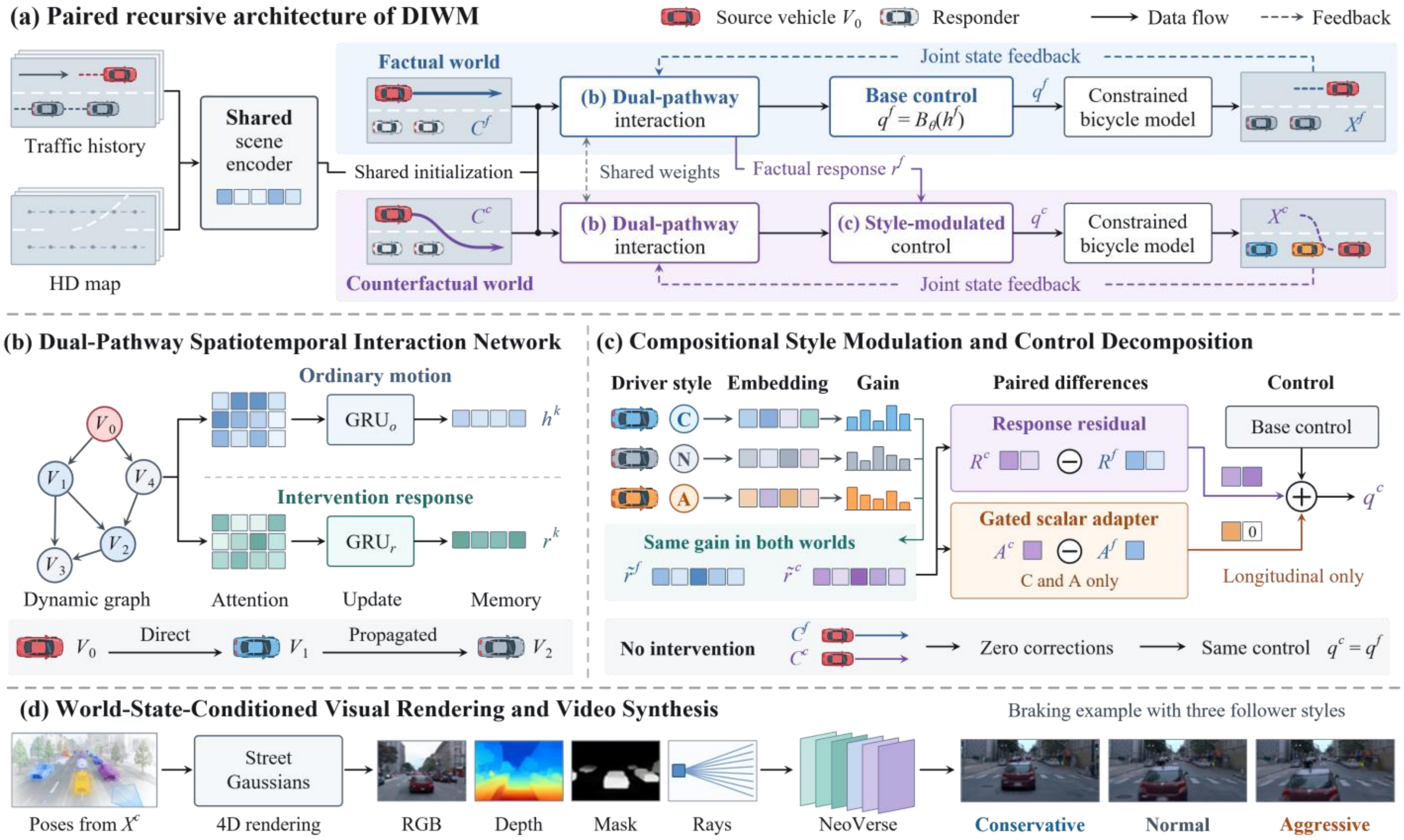

**Fig. 2.** Architecture of the Diverse Interactive World Model.

For vehicle $i$, a masked gated recurrent unit (GRU) encodes $\mathbf{H}_i$ in its local frame at $t = 0$, using nine-dimensional features of normalized displacement, heading orientation, local velocity, dimensions, and observation validity:

$$\mathbf{e}_i^{\text{hist}} = \text{GRU}_{\text{hist}}(\mathbf{H}_i, \mathbf{B}_i) \tag{2}$$

Map polylines in the same local frame are encoded by multilayer perceptrons (MLPs), max-pooled pointwise, and aggregated by distance-attenuated attention. The map embedding $\mathbf{e}_i^{\text{map}}$ yields the fused representation $\mathbf{e}_i = \mathbf{e}_i^{\text{hist}} + \mathbf{e}_i^{\text{map}}$, which initializes both recurrent memories:

$$\mathbf{h}_{i,0}^f = \mathbf{h}_{i,0}^c = \mathbf{e}_i \tag{3}$$

$$\mathbf{r}_{i,0}^f = \mathbf{r}_{i,0}^c = P_r \mathbf{e}_i \tag{4}$$

where $\mathbf{h}_{i,0}^k \in \mathbb{R}^{64}$ and $\mathbf{r}_{i,0}^k \in \mathbb{R}^{128}$ are ordinary-motion and intervention-response memories, and $\mathbf{P}_r$ is a learned linear projection. States and accelerations are initialized from the terminal observation boundary and valid historical speeds, respectively.

### *2) Dual-Pathway Spatiotemporal Interaction Network*

DIWM rebuilds the interaction graph at each step using separately parameterized ordinary-motion ($o$) and intervention-response ($r$) pathways. Each pathway shares parameters across the factual and counterfactual worlds.

At transition $t = 0, \ldots, T-1$, world $k$ uses the next prescribed source state and current endogenous states:

$$\boldsymbol{\xi}_{i,t}^k = \begin{cases} \mathbf{c}_{t+1}^k, & i = 0, \\ \mathbf{s}_{i,t}^k, & i \neq 0. \end{cases} \tag{5}$$

For pathway $b \in \{o, r\}$, set $\boldsymbol{\mu}_{i,t}^{o,k} = \mathbf{h}_{i,t}^k$ and $\boldsymbol{\mu}_{i,t}^{r,k} = \mathbf{r}_{i,t}^k$. Edge features $\boldsymbol{\varphi}_{ij,t}^k$ and inter-vehicle distances $d_{ij,t}^k$ are computed from the interaction states $\xi_{i,t}^k$ and $\xi_{j,t}^k$, encoding relative position, heading, velocity, and longitudinal clearance. Previous-transition acceleration $a_{i,t}^{\text{prev},k}$, available at $t$ and initialized from history, defines $\mathbf{a}_{ij,t}^k = \left[a_{i,t}^{\text{prev},k}, a_{j,t}^{\text{prev},k}\right]^\top$. The edge from sender $j$ to receiver $i$ is

$$\begin{aligned} \mathbf{e}_{ij,t}^{b,k} = {} & \text{SiLU}(\phi_{\text{edge}}^b(\boldsymbol{\varphi}_{ij,t}^k) + W_s^b \boldsymbol{\mu}_{j,t}^{b,k} \\ & + W_r^b \boldsymbol{\mu}_{i,t}^{b,k} + W_a^b \mathbf{a}_{ij,t}^k) \end{aligned} \tag{6}$$

where SiLU is the sigmoid linear unit. Valid neighbors $\mathcal{N}_{i,t}^k$ lie within $100\,\text{m}$, with attention scores

$$\begin{aligned} l_{ij,t}^{b,k} = {} & \phi_{\text{score}}^b(\mathbf{e}_{ij,t}^{b,k}) - \frac{d_{ij,t}^k}{40\text{m}} \\ & + \text{LSE}(\pi_{ij,t}^{\text{follow},k}, \pi_{ij,t}^{\text{conflict},k}) \end{aligned} \tag{7}$$

and the aggregated message is

$$\mathbf{m}_{i,t}^{b,k} = \sum_{j \in \mathcal{N}_{i,t}^k} \text{softmax}_j\,(l_{ij,t}^{b,k}) \phi_{\text{msg}}^b(\mathbf{e}_{ij,t}^{b,k}) \tag{8}$$

where $d_{ij,t}^k$ is inter-vehicle distance and $\text{LSE}(x, y) = \log(\exp(x) + \exp(y))$. Priors $\pi^{\text{follow}}$ and $\pi^{\text{conflict}}$ encode longitudinal corridor alignment and crossing or merging interactions. Softmax uses valid neighbors; a zero-message null neighbor yields a zero aggregate when none is valid.

The pathway memories are updated using separate recurrent units:

$$\mathbf{h}_{i,t+1}^{k} = \mathrm{GRU}_o(\mathcal{F}_o(\mathbf{e}_i, \mathbf{o}_{i,t}^{k}, \mathbf{m}_{i,t}^{o,k}), \mathbf{h}_{i,t}^{k}) \tag{9}$$

$$\mathbf{r}_{i,t+1}^{k} = \mathrm{GRU}_r(\mathcal{F}_r(P_r\mathbf{e}_i, \mathbf{o}_{i,t}^{k}, \mathbf{m}_{i,t}^{r,k}), \mathbf{r}_{i,t}^{k}) \tag{10}$$

where $\mathbf{o}_{i,t}^{k}$ contains vehicle kinematics and rollout progress, and $\mathcal{F}_o$ and $\mathcal{F}_r$ are feature-fusion networks.

### *3) Compositional Style Modulation and Control Decomposition*

This module maps categorical driving-style labels to differences in control decisions. Directly adding style-dependent offsets to predicted trajectories can introduce unwarranted deviations even when no intervention is applied. To make style effects specific to intervention responses, DIWM combines persistent style embeddings, channel-wise feature modulation, and residual decomposition of the control outputs.

For each endogenous vehicle, embedding $\mathbf{e}_i^z = \mathrm{Emb}(z_i) \in \mathbb{R}^{16}$ defines a gain $\mathbf{g}_i \in \mathbb{R}^{128}$ that modulates response memory:

$$\mathbf{g}_i = \mathbf{1} + \tanh(W_g\mathbf{e}_i^z + \mathbf{b}_g) \tag{11}$$

$$\tilde{\mathbf{r}}_{i,t}^{k} = \mathbf{g}_i \odot \mathbf{r}_{i,t+1}^{k}. \tag{12}$$

where $\odot$ denotes elementwise multiplication; $\tilde{\mathbf{r}}_{i,t}^{k}$ determines controls from $t$ to $t+1$. The unconstrained vector $\mathbf{q}_{i,t}^{k} = \left[q_{a,i,t}^{k}, q_{\kappa,i,t}^{k}\right]^{\top}$ contains acceleration and curvature variables. Factual control is

$$\mathbf{q}_{i,t}^{f} = \mathcal{B}_\theta(\mathbf{h}_{i,t+1}^{f}) \tag{13}$$

A gated scalar adapter adds longitudinal corrections for non-Normal styles:

$$\begin{gathered} \delta_{i,t}^{A} = \mathbb{1}[z_i \neq \mathrm{Normal}] \\ \times [\mathcal{A}_\eta(\tilde{\mathbf{r}}_{i,t}^{c}, \mathbf{e}_i^z) - \mathcal{A}_\eta(\tilde{\mathbf{r}}_{i,t}^{f}, \mathbf{e}_i^z)] \end{gathered} \tag{14}$$

Counterfactual control combines ordinary motion, the paired response residual, and the adapter correction:

$$\begin{gathered} \mathbf{q}_{i,t}^{c} = \mathcal{B}_\theta(\mathbf{h}_{i,t+1}^{c}) + \mathcal{R}_\theta(\tilde{\mathbf{r}}_{i,t}^{c}, \mathbf{e}_i^z) \\ -\mathcal{R}_\theta(\tilde{\mathbf{r}}_{i,t}^{f}, \mathbf{e}_i^z) + \begin{bmatrix} \delta_{i,t}^{A} \\ 0 \end{bmatrix} \end{gathered} \tag{15}$$

where $\mathcal{B}_\theta$, $\mathcal{R}_\theta$, and $\mathcal{A}_\eta$ are the ordinary-motion head, two-dimensional response head, and gated scalar adapter for longitudinal response intensity, respectively.

### *4) Kinematically Constrained Execution and Influence Propagation*

The kinematic executor applies piecewise-differentiable vehicle limits to acceleration and curvature requests, integrates them into future states, and feeds the executed states back into the interaction network via recursive state feedback.

For endogenous vehicles, the acceleration request is

$$\begin{gathered} a_{i,t}^{\mathrm{req},k} = clip(a_{i,t}^{\mathrm{prev},k} + J_{\max}\Delta t\tanh(q_{a,i,t}^{k}), \\ a_{\min}, a_{\max}) \end{gathered} \tag{16}$$

where $\Delta t$ is the time step, $a_{\min}$ and $a_{\max}$ are acceleration bounds, and $J_{\max} = 6\,\mathrm{m\,s^{-3}}$ limits the pre-clipping acceleration increment through $J_{\max}\Delta t$. The midpoint speed is

$$v_{i,t}^{\mathrm{mid},k} = \frac{v_{i,t}^{k} + max(v_{i,t}^{k} + a_{i,t}^{\mathrm{req},k}\Delta t, 0)}{2} \tag{17}$$

The curvature request is

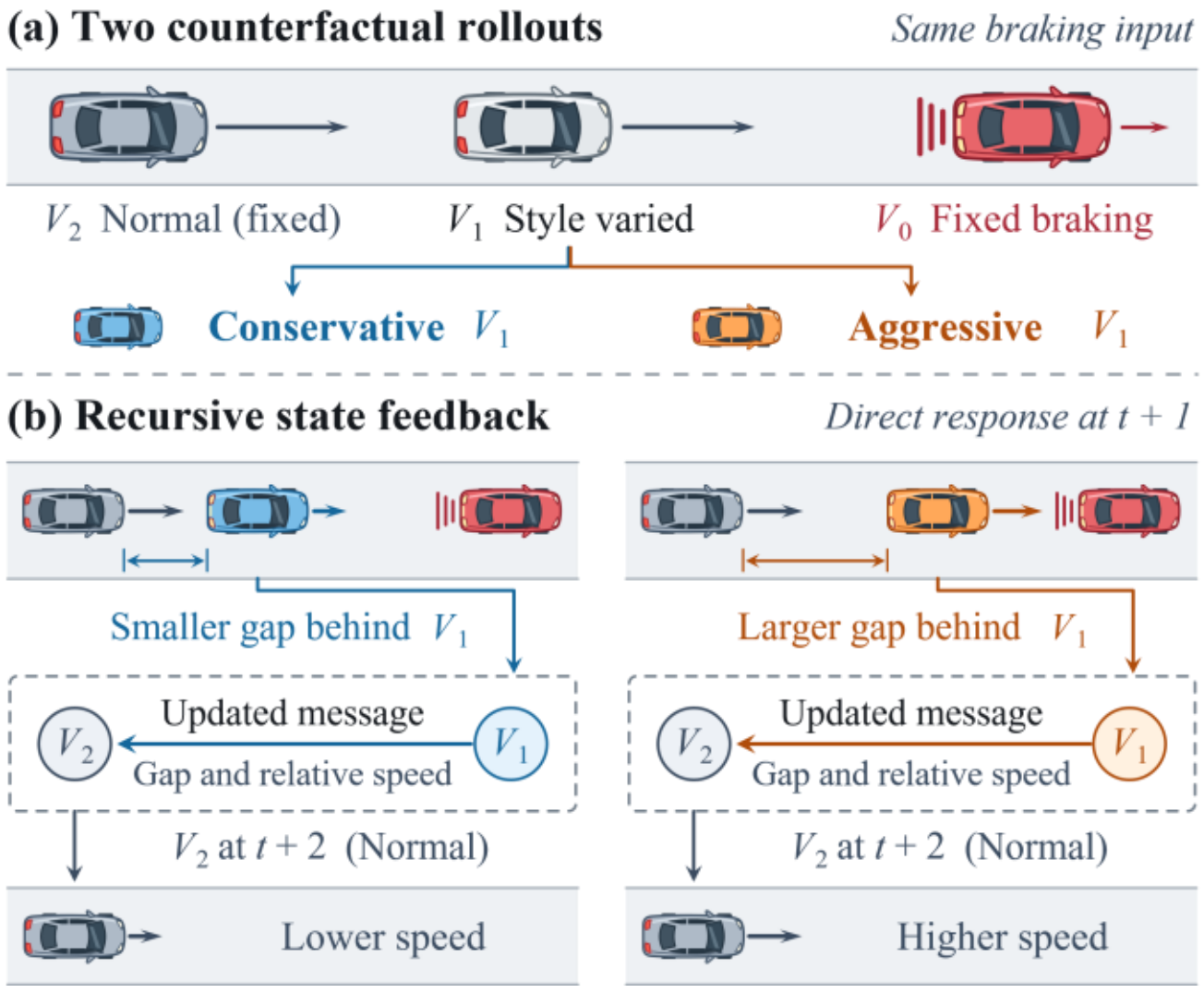

**Fig. 3.** Propagation of a driving-style change through recursive state feedback.

$$\begin{gathered} \kappa_{i,t}^{\mathrm{req},k} = \tanh(q_{\kappa,i,t}^{k}) \\ \times\, min\left(\begin{gathered} \frac{\tan\delta_{\max}}{L_i}, \frac{a_{\mathrm{lat},max}}{max[(v_{i,t}^{\mathrm{mid},k})^2, \epsilon_2]}, \\ \frac{\omega_{\max}}{\max(v_{i,t}^{\mathrm{mid},k}, \epsilon_1)} \end{gathered}\right) \end{gathered} \tag{18}$$

where $L_i$ is the effective wheelbase; $\delta_{\max}$, $a_{\mathrm{lat},\max}$, and $\omega_{\max}$ bound steering angle, lateral acceleration, and yaw rate. Positive constants $\epsilon_1$ and $\epsilon_2$, with units matching their denominators, prevent division by zero. A midpoint bicycle integrator advances endogenous vehicles; the source follows its prescribed state:

$$\mathbf{s}_{i,t+1}^{k} = \begin{cases} \mathbf{c}_{t+1}^{k}, & i = 0, \\ \mathrm{BicycleStep}(\mathbf{s}_{i,t}^{k}, a_{i,t}^{\mathrm{req},k}, \kappa_{i,t}^{\mathrm{req},k}), & i \neq 0. \end{cases} \tag{19}$$

After each integration step, the executed acceleration updates the stored value as $a_{i,t+1}^{prev,k} = a_{i,t}^{req,k}$ for the next transition. A style change for vehicle $j$ may change $\mathbf{s}_{j,t+1}^{c}$; at $t+1$, this updates $\boldsymbol{\varphi}_{ij,t+1}^{c}$ and messages to vehicle $i$, affecting its state at $t+2$. Recurrence propagates responses beyond immediate neighbors, including Normal-style vehicles.

As illustrated in Fig. 3, changing the driving style of a single vehicle can induce heterogeneous responses in surrounding vehicles whose own styles remain unchanged. Specifically, the style-dependent response of $V_1$ modifies its executed state at $t+1$, thereby altering the pairwise interaction features and messages received by $V_2$. Through recursive state feedback, this local variation propagates to $V_2$ at $t+2$, enabling DIWM to capture the emergence of diverse multi-agent interactions under an identical source intervention.

## *C. World-State-Conditioned Visual Rendering and Video Synthesis*

Multi-vehicle trajectories drive geometry-consistent 3D scenario rendering followed by conditional video synthesis.

#### *1) Geometry-Consistent 4D Rendering*

Counterfactual poses $\left(p_{i,t}^{x,c}, p_{i,t}^{y,c}, \psi_{i,t}^{c}\right)$ align with reconstructed scenario assets in a common world frame containing static background Gaussians and rigid vehicle nodes. Vehicle poses define object transformations $\mathbf{T}_{i,t}^{c}$, and the camera-mounted ego vehicle (whether acting as $V_0$ or an endogenous responder) defines the camera trajectory $\mathbf{T}_{\mathrm{cam},t}^{c}$.

The StreetGS configuration in DriveStudio [23] implements Street Gaussians [24] using 3D Gaussian splatting (3DGS) [25]. Given the Gaussian scenario $\mathcal{G}_{0:T}^{c}$, camera poses, and intrinsic matrix $\mathbf{K}$, it renders synchronized guidance:

$$\{\mathbf{I}^c, \mathbf{D}^c, M_{\mathrm{vis}}^{c}\} = \mathcal{R}_{\mathrm{3DGS}}(\mathcal{G}_{0:T}^{c}, \mathbf{T}_{\mathrm{cam},0:T}^{c}, \mathbf{K}) \tag{20}$$

Outputs comprise floating-point RGB images $\mathbf{I}^c$, depth maps $\mathbf{D}^c$, and object-visibility support masks $M_{\mathrm{vis}}^{c}$. Joint rendering of the background, vehicles, and sky captures pose-dependent visibility and occlusion. Object attribution uses the same compositing process; coverage and depth validity identify reliable guidance regions.

#### *2) Conditional Generative Video Synthesis*

A pretrained NeoVerse generator with a Wan 2.1 14B backbone [26], [27] receives rendered RGB, depth, camera-ray representations $\mathbf{P}(\mathbf{T}_{\mathrm{cam}}^{c}, \mathbf{K})$, and masks through its control branch. At denoising step $\tau$, diffusion transformer (DiT) block $l$ is conditioned as

$$\begin{aligned} \mathbf{c}_{l,\tau}^{\mathrm{ctrl}} = \mathcal{C}_{\mathrm{NV},l}(&\boldsymbol{\zeta}_{\tau}^{c}, \tau; VAE(\mathbf{I}^c), \\ &\mathrm{VAE}(\mathbf{D}^c), \mathbf{P}, M_{\mathrm{vis}}^{c}) \end{aligned} \tag{21}$$

$$\mathbf{b}_{l,\tau}^{c} \leftarrow \mathbf{b}_{l,\tau}^{c} + \lambda_{\mathrm{ctrl}} \mathbf{c}_{l,\tau}^{\mathrm{ctrl}} \tag{22}$$

where $\boldsymbol{\zeta}_{\tau}^{c}$ is the video latent at $\tau$, $\mathcal{C}_{\mathrm{NV},l}$ supplies control features to block $l$, $\mathbf{b}_{l,\tau}^{c}$ is its representation, and $\lambda_{\mathrm{ctrl}}$ sets guidance strength. VAE denotes variational autoencoder encoding. Decoding $\mathbf{V}^c = \mathrm{Decode}(\boldsymbol{\zeta}_{0}^{c})$ yields 50-frame previews at $960 \times 640$ pixels, conditioned on style-modulated trajectories through geometric guidance.

### *D. Staged Learning with Factual-Anchored Supervision*

Base-model training precedes style adaptation with the base parameters frozen.

#### *1) Offline Factual-Anchored Style Teacher*

With paired real-world counterfactual observations generally unavailable, an offline physics-guided teacher combines factual trajectory tracking, IDM car-following preferences, and directed merging and crossing logic to define the reference acceleration under an active counterfactual intervention ($C^c \neq C^f$):

$$a_{i,t}^{\star,c} = a_{i,t}^{\mathrm{track},f} + u_{i,t}^{c}(z_i) - u_{i,t}^{f}(\mathrm{Normal}) \tag{23}$$

where $a_{i,t}^{track,f}$ is factual tracking acceleration and $u_{i,t}^{k}(z)$ is the teacher’s style-dependent acceleration contribution in world $k$. When $C^c = C^f$, the reference reduces to factual tracking $a_{i,t}^{track,f}$.

#### *2) Group-Balanced Style Adaptation*

Stage 1 trains the base parameters $\theta$ on factual and teacher-supervised counterfactual trajectories; Stage 2 freezes $\theta$ and optimizes only the gated scalar adapter parameters $\eta$.

Instances are grouped into four cohorts according to their interaction depth, defined as the minimum hop distance from the intervention source $V_0$ along the teacher’s causal interaction graph: direct responses, propagated responses, untraced responses, and weak effects. The weak cohort contains instances with reference peak position effects below 0.05 m for response supervision, or reference peak style differences below 0.1 m for contrast supervision. The group-balanced objective combines style-contrast discrepancy $E_{\mathrm{ctr}}$ (against reference contrast $\Gamma^\star$), response-trajectory error $E_{\mathrm{rsp}}$ (against paired reference shift $\Delta p^\star$), and absolute speed-profile error $E_{\mathrm{spd}}$ (against the teacher speed profile):

$$\mathcal{L}_{\mathrm{adapt}}(\eta) = 3\mathcal{B}_w(\mathcal{E}_{\mathrm{ctr}}) + \mathcal{B}_w(\mathcal{E}_{\mathrm{rsp}}) + 0.3\mathcal{B}_1(\mathcal{E}_{\mathrm{spd}}) \tag{24}$$

For per-instance error $\mathcal{E}_i$, group-balanced aggregation is

$$\mathcal{B}_w(\mathcal{E}) = \frac{\sum_{g \in \mathcal{K}^+} w_g \left[ \frac{1}{|\mathcal{C}_g|} \sum_{i \in \mathcal{C}_g} \mathcal{E}_i \right]}{\sum_{g \in \mathcal{K}^+} w_g} \tag{25}$$

where $\mathcal{C}_g$ contains instances in group $g$, $\mathcal{K}^+$ indexes nonempty groups, and $\mathcal{B}_1$ uses unit weights. With $\mathbf{w} = [1,1,1,4]$, the larger weight penalizes unsupported variations in weakly affected vehicles, while response-group terms supervise valid interaction effects across rollout steps. The four weights correspond, in order, to the direct, propagated, untraced, and weak cohorts.

## IV. EXPERIMENTS AND RESULTS

### *A. Experimental Setup*

To comprehensively evaluate the proposed DIWM, we design an extensive experimental framework that validates its three core capabilities: (1) heterogeneous driving style generation and response preservation under counterfactual interventions, (2) spatiotemporal propagation of multi-agent interactions across dense traffic networks, and (3) synchronized trajectory-to-visual traceable synthesis. The empirical evaluation is primarily conducted using the Waymo Open Motion Dataset (WOMD) [28], comprising 6,149 training scenarios and 680 validation scenarios. The test scenarios were specifically selected from the WOMD dataset (after excluding those chosen for the training and validation sets) to suit different evaluation tasks and objectives; the specific selection criteria and quantities for each evaluation task are detailed in their respective experimental sections. Furthermore, the Waymo video dataset is incorporated exclusively to support the trajectory-driven counterfactual interactive video synthesis pipeline.

We compare DIWM against three learned interactive models and three training-free reference systems. The learned baselines comprise ProSim [29], CtRL-Sim-SD (the behavioral checkpoint released with ScenarioDreamer [30]), and VBD [21]. The training-free reference systems include History-Replay (where surrounding vehicles replay their logged futures and ignore the intervention), a reactive IDM+MOBIL simulator [10], [31] with default parameters, and constant-velocity extrapolation (added in the real-log experiment). As synthesized in Section II-A and Table I, most existing state-of-the-art (SOTA) models (e.g., DriveDreamer-2, Orbis 2, World Engine, and DriveWorld) either treat background traffic as fixed open-loop trajectories, restrict controls strictly to ego motion, or focus solely on spatial occupancy prediction. Including these non-interactive or non-modulatable models would introduce evaluation bias.

## *B. Evaluation Metrics*

We evaluated the performance of DIWM using the following metrics and indicated the recommended optimization directions using ↓ (where a lower value is better) and ↑ (where a higher value is better).

*1) Factual Trajectory and Event Fidelity:* Non-intervention accuracy is evaluated against logged ground truth (GT) via Average Displacement Error (ADE, m ↓) and Final Displacement Error (FDE, m ↓) over active endogenous agents $\mathcal{A}_s$ and valid forecast steps $\mathcal{M}_{s,i}$ (excluding the externally prescribed source vehicle $V_0$):

$$\mathrm{ADE} = \frac{1}{|S|}\sum_{s\in S}\frac{1}{|\mathcal{A}_s|}\sum_{i\in\mathcal{A}_s}\frac{1}{|\mathcal{M}_{s,i}|}\sum_{k\in\mathcal{M}_{s,i}}\left\|\mathrm{p}_{s,i}^{k,f}-\mathrm{p}_{s,i}^{k,\mathrm{GT}}\right\|_2 \tag{26}$$

$$\mathrm{FDE} = \frac{1}{|S_T|}\sum_{s\in S_T}\frac{1}{|\mathcal{A}_s^T|}\sum_{i\in\mathcal{A}_s^T}\left\|\mathrm{p}_{s,i}^{T,f}-\mathrm{p}_{s,i}^{T,\mathrm{GT}}\right\|_2 \tag{27}$$

where $S$ denotes eligible scenarios, $S_T$ and $\mathcal{A}_s^T$ restrict evaluation to scenarios and agents valid at the terminal step $T$, and superscripts $f$ and $c$ index factual and counterfactual rollouts. On held-out human following interactions, event-level fidelity is further quantified by speed mean absolute error (MAE, m/s ↓), Gap err. (m ↓, longitudinal spacing MAE), Onset err. (s ↓, reaction-onset timing error on matched responses), Missed (% ↓, false-negative rate on real reactions), and False (% ↓, false-positive onset rate on non-reacting events).

*2) Counterfactual Effect, Style Contrast, and Ablation Diagnostics (Tables VIII and IX):* Given factual and counterfactual planar positions $\mathrm{p}_{s,i}^{k,f}$ and $\mathrm{p}_{s,i}^{k,c}(Z)$ of receiver $i$ in scenario $s$ at step $k$, the paired intervention effect $\Delta\mathrm{p}_{s,i}^{k}(Z)$ and style contrast $\Gamma_{s,i}^{k}(Z)$ relative to the all-Normal assignment $Z_N$ are

$$\Delta p_{s,i}^{k}(Z) = p_{s,i}^{k,c}(Z) - p_{s,i}^{k,f} \tag{28}$$

$$\Gamma_{s,i}^{k}(Z) = p_{s,i}^{k,c}(Z) - p_{s,i}^{k,c}(Z_N) \tag{29}$$

Let $\langle\cdot\rangle$ denote hierarchical macro-averaging over valid forecast steps, actors/configurations, and eligible scenarios, and let $\star$ mark mechanism-generated reference trajectories. Style-contrast error $E_{\mathrm{style}}$ (reported as Style-contrast err., m ↓ in Table VIII) is defined as

$$E_{\mathrm{style}} = \langle\|\Gamma(Z) - \Gamma^{\star}(Z)\|_2\rangle \tag{30}$$

We additionally report: No-op error (m ↓), mean paired displacement under identical source commands ($C^c = C^f$); Affected effect err. and Propagated effect err. (m ↓), measuring $\langle\|\Delta\mathrm{p} - \Delta\mathrm{p}^{\star}\|2\rangle$ over all reference-affected vehicles and downstream receivers (reference depth $\geq 2$), respectively; Weak-style spread (m ↓), $\langle\|\Gamma(Z)\|_2\rangle$ restricted to reference-weak contrasts to measure unintended spatial spillover; and Neighbor coverage (% ↑), the fraction of Normal receivers exhibiting a reference-consistent response induced by style-altered neighbors. For binary response detections $r_{s,i}^{\star}, \hat{r}_{s,i} \in \{0,1\}$ (peak paired displacement $> 0.5\,\mathrm{m}$), spatial selectivity is measured by Response Precision (% ↑), averaged across scenarios with positive detections:

$$\mathrm{Precision}_s = \frac{\sum_i r_{s,i}^{\star}\,\hat{r}_{s,i}}{\sum_i \hat{r}_{s,i}} \tag{31}$$

*3) Interaction Propagation and Traffic Consistency Diagnostics (Tables II and III):* Across paired speed effects $\Delta v_{s,i}^{k} = v_{s,i}^{k,c} - v_{s,i}^{k,f}$ ($\Delta t = 0.1\,\mathrm{s}$), we define diagnostics for multi-hop propagation, spatial locality, and safety:

Propagation Direction Consistency (PDC, % ↑) and Chain Propagation Success Rate (CPSR, % ↑): Define the sustained deceleration indicator

$$R_{s,i} = \mathbb{I}\begin{bmatrix} \exists k:\ 0.5 \leq k\Delta t, \\ (k+2)\Delta t \leq d_{s,i}, \\ \Delta v_{s,i}^{k:k+2} \leq -0.3\,\mathrm{m/s} \end{bmatrix} \tag{32}$$

where eligibility follows a model-independent kinematic envelope ($V_1$ initially constant-velocity; $V_2$ mirroring $V_1$'s speed loss after $1.5\,\mathrm{s}$) triggered by $t_{s,i}^{\mathrm{risk}} \leq 4.5\,\mathrm{s}$ (aligned gap $< \max(2\,\mathrm{m}, v\cdot 1\,\mathrm{s})$ or time to collision (TTC) satisfying $\mathrm{TTC} < 3\,\mathrm{s}$, with source-induced gap loss $\geq 1\,\mathrm{m}$ or speed loss $\geq 0.3\,\mathrm{m/s}$) and deadline $d_{s,i} = \min(5, t_{s,i}^{\mathrm{risk}} + 1.5)$ s. With $A_{s,i}$ indicating pre-intervention drift ($|\Delta v| > 0.05\,\mathrm{m/s}$) and $W_{s,i}$ indicating three consecutive post-deadline accelerations $\geq 0.3\,\mathrm{m/s^2}$ while $\mathrm{TTC} < 3\,\mathrm{s}$ or the gap is below threshold (lateral offset $< 2.5\,\mathrm{m}$),

$$P_{s,i} = R_{s,i}(1 - A_{s,i})(1 - W_{s,i}) \tag{33}$$

$$\mathrm{PDC} = \frac{1}{|S_P|}\sum_{s\in S_P}\frac{1}{|E_s|}\sum_{i\in E_s} P_{s,i} \tag{34}$$

$$\mathrm{CPSR} = \frac{1}{|S_2|}\sum_{s\in S_2} P_{s,1}\,P_{s,2}L_{s,1}L_{s,2} \tag{35}$$

where $E_s$ denotes eligible receivers in scenarios $S_P$, $S_2$ denotes two-hop scenarios ($V_0 \to V_1 \to V_2$), and $L_{s,i}$ enforces lateral offset $< 2.5\,\mathrm{m}$ and heading difference $< 30^{\circ}$ at onset.

False Response Rate (FRR, % ↓): Quantifies spurious reactions across unrelated agents $U_s$ (selected via initial and ballistic distances) in scenarios $S_U$, where $F_{s,i}$ indicates mean paired displacement $> 0.5\,\mathrm{m}$ or three consecutive speed effects $> 0.3\,\mathrm{m/s}$:

$$\mathrm{FRR} = \frac{1}{|S_U|}\sum_{s\in S_U}\frac{1}{|U_s|}\sum_{i\in U_s} F_{s,i} \tag{36}$$

Physically Valid Style Diversity Rate (PVSDR, % ↑): Measures the joint rate of meaningful Conservative–Aggressive contrast ($D_s$: mean speed contrast $\geq 0.3\,\mathrm{m/s}$, minimum gap $\geq 1\,\mathrm{m}$, or onset shift $\geq 0.3\,\mathrm{s}$), chain completion $C_s(z)$ across Conservative (C), Normal (N), and Aggressive (A) styles $z \in \{C, N, A\}$, and collision-free positive chain gaps ($H_s$):

$$\mathrm{PVSDR} = \frac{1}{|S_2|}\sum_{s\in S_2} D_s\,H_s \prod_{z\in\{C,N,A\}} P_{s,1}(z)C_s(z) \tag{37}$$

TABLE II
COMPARISON OF COUNTERFACTUAL INTERACTION PROPAGATION AND TRAFFIC REALISM

| Model | ADE (m) ↓ | PDC (%) ↑ | CPSR (%) ↑ | FRR (%) ↓ |
| --- | --- | --- | --- | --- |
| ProSim | 2.78 | 90.00 | 84.00 | 37.10 |
| CtRL-Sim-SD | 1.23 | 83.30 | 68.80 | 75.20 |
| VBD | 2.89 | 0.30 | 0 | 5.80 |
| DIWM | 0.89 | 96.70 | 94.00 | 1.90 |

TABLE III
NATIVE-CONTROL DIVERSITY AND FIXED-CONTROL PROPAGATION ON THE MULTI-VEHICLE BRAKING COHORT

| Model | Separation (m) | $V_2$ propagation (%) | $V_3$ propagation (%) | PVSDR (%) |
| --- | --- | --- | --- | --- |
| ProSim | 3.69 | 30.0 | 56.2 | 16.0 |
| CtRL-Sim-SD | 0.040 | 0.6 | 0.5 | 0.6 |
| VBD | 6.45 | 0.0 | 0.0 | 4.8 |
| DIWM | 1.36 | 62.0 | 62.5 | 50.0 |

Local-Control Separation and Downstream Propagation (Table III): When only $V_1$ varies across operating points $a, b \in \{C, N, A\}$, single-agent controllability is measured by

$$D_{\text{sep}} = \frac{1}{3} \sum_{a<b} \left\langle \left\| \mathrm{p}_1^{k,c,a} - \mathrm{p}_1^{k,c,b} \right\|_2 \right\rangle \tag{38}$$

With $V_2$ fixed to Normal, let $x_k = v_1^{k,V_1=C} - v_1^{k,V_1=A}$ and $y_k = v_2^{k,V_1=C} - v_2^{k,V_1=A}$. The $\mathrm{V}_2$ propagation rate (% ↑) requires mean $|y_k| \geq 0.1\,\text{m/s}$, onset lag in $[-0.2, 1.5]\,\text{s}$, CPSR/safety satisfaction, and lagged cosine similarity (zero for zero-norm pairs)

$$\max_{l \in \{0,\ldots,15\}} \frac{\langle x_{5:50-l},\, y_{5+l:50} \rangle}{\|x_{5:50-l}\|_2 \|y_{5+l:50}\|_2} > 0.2 \tag{39}$$

The $\mathrm{V}_3$ propagation rate (% ↑) extends this to three-hop transmission onto $V_3$ (historical $V_2$-following $\geq 80\%$ of observed steps, initial speed $\geq 4\,\text{m/s}$, sustained contrast $\geq 0.1\,\text{m/s}$, downstream onset within $1.5\,\text{s}$ with $0.2\,\text{s}$ tolerance, and zero new overlap).

*4) Distributional Realism:* Behavioral realism across car-following, braking, lane-changing, and merging events is quantified via biased empirical squared Maximum Mean Discrepancy ($\text{MMD}^2$ ↓) between generated scenario-level feature vectors $\{\mathrm{x}_i\}_{i=1}^n$ and human reference vectors $\{\mathrm{y}_j\}_{j=1}^m$:

$$\begin{aligned} \text{MMD}^2 = {} & \frac{1}{n^2} \sum_{i,j=1}^{n} k\left(\mathrm{x}_i, \mathrm{x}_j\right) + \frac{1}{m^2} \sum_{i,j=1}^{m} k\left(\mathrm{y}_i, \mathrm{y}_j\right) \\ & - \frac{2}{nm} \sum_{i=1}^{n} \sum_{j=1}^{m} k\left(\mathrm{x}_i, \mathrm{y}_j\right) \end{aligned} \tag{40}$$

where $k(\cdot,\cdot)$ is a radial basis function (RBF) kernel parameterized by calibration-fixed interquartile-range scaling and median-distance bandwidth.

*5) Counterfactual Video Quality and Trajectory–Video Alignment (Table VII):* Across all 92 generated video rollouts, geometric alignment is evaluated via a frozen YOLOv8x-seg detector using mean intersection over union (mIoU, ↑, projected-to-detected vehicle mask overlap), Center error (px ↓, centroid drift), and Recall (% ↑, detection rate of planned vehicles). Visual fidelity and temporal consistency are measured by learned perceptual image patch similarity (LPIPS, ↓), Fréchet inception distance (FID, ↓), and Fréchet video distance (FVD, ↓) on factual reference views, alongside consecutive-frame Contrastive Language–Image Pre-training (CLIP) similarity (↑) and flow-warped normalized RGB $L_1$ error (↓) across counterfactual viewpoints.

TABLE IV
BEHAVIOR DISTRIBUTION DISCREPANCY ON 800 HELD-OUT REAL EVENTS

| Model | Following $\text{MMD}^2$ ↓ | Braking $\text{MMD}^2$ ↓ | Lane change $\text{MMD}^2$ ↓ | Merge $\text{MMD}^2$ ↓ |
| --- | --- | --- | --- | --- |
| DIWM | **0.0003** | **0.0001** | **0.0033** | **0.0018** |
| ProSim | 0.0354 | 0.0130 | 0.0656 | 0.0358 |
| CtRL-Sim-SD | 0.0004 | 0.0017 | 0.0073 | 0.0036 |
| VBD | 0.2085 | 0.3477 | 0.0382 | 0.3813 |
| IDM+MOBIL | 0.0205 | 0.0038 | 0.0153 | 0.1371 |
| Multi-style IDM+MOBIL | 0.0159 | 0.0038 | 0.0134 | 0.1484 |

Multi-style IDM+MOBIL draws C/N/A uniformly per vehicle with the teacher parameters.

TABLE V
REAL-LOG ACCURACY OF THE FOLLOWER RESPONSE ON 800 HELD-OUT EVENTS

| Model | ADE (m) ↓ | FDE (m) ↓ | Speed MAE (m/s) ↓ | Gap err. (m) ↓ | Onset err. (s) ↓ | Missed (%) ↓ | False (%) ↓ |
| --- | --- | --- | --- | --- | --- | --- | --- |
| DIWM | **1.55** | **3.45** | **0.75** | **2.09** | **0.62** | **7.3** | 10.00 |
| CtRL-Sim-SD | 1.96 | 4.47 | 1.07 | 3.07 | 1.08 | 32.9 | 5.40 |
| ProSim | 3.25 | 7.14 | 1.52 | 3.05 | 1.02 | 28.2 | 7.20 |
| VBD | 6.18 | 16.27 | 3.48 | 12.63 | 0.64 | 47.3 | **3.90** |
| IDM+MOBIL | 3.24 | 7.84 | 1.52 | 2.46 | 0.64 | 23.2 | 7.30 |
| ConstVel | 4.59 | 12.43 | 2.36 | 8.96 | — | 61.2 | 0 |

## *C. Comparative Analysis with SOTA Models*

### *1) Comparison of Interactive Behavior Diversity and Propagation Effects*

In the comparative experiments, we select 150 test scenarios to evaluate the models on factual and counterfactual reasoning. Factual reasoning involves providing the ground-truth future trajectory of any vehicle in a given scenario to infer the future trajectories of surrounding vehicles, which evaluates the model’s accuracy in future world reasoning. Counterfactual reasoning involves counterfactually altering the future trajectory of any vehicle in each scenario and requiring the model to infer the future trajectories of all other surrounding vehicles. As shown in Table II, in factual reasoning, DIWM maintains superior factual trajectory reasoning fidelity, achieving an ADE of $0.894\,\text{m}$. In counterfactual reasoning, DIWM achieves a PDC of 96.7% and a CPSR of 94.0%, significantly outperforming ProSim and CtRL-Sim-SD. Furthermore, DIWM successfully suppresses false activation, achieving an extremely low FRR of 1.90%. These results demonstrate that, compared with state-of-the-art models, DIWM achieves a marked improvement in the physical compliance of counterfactual rea-soning within multi-vehicle behavioral interactions. Training-free reference systems are excluded from Table II and evaluated in the distributional and physical-compliance benchmarks below.

In real-world multi-vehicle car-following scenarios, given the same deceleration behavior of the lead vehicle, the style-dependent deceleration response of the immediately following vehicle directly influences the behaviors of subsequent vehicles. For instance, given a sharp emergency braking response, trailing vehicles must also brake rapidly to avoid collisions. This phenomenon is termed the propagation effect of driving style impacts in multi-vehicle interactions. To rigorously evaluate multi-vehicle interaction modeling capabilities, a controlled-variable experiment was designed to assess each model’s proficiency in modeling multi-vehicle interaction chains and effect propagation. In the extracted car-following scenarios, vehicles are indexed sequentially: $V_0$ denotes the leading vehicle whose future behavior is counterfactually forced in the experiment, while $V_1$, $V_2$, and $V_3$ represent the subsequent following vehicles in order. In the experiment, a counterfactual trajectory (e.g., a specific deceleration) is imposed on $V_0$, and counterfactual driving style labels (conservative, normal, aggressive) are assigned to $V_1$. During counterfactual rollout, based on the counterfactual $V_0$ trajectory and the style label of $V_1$, the model infers the future trajectories of all vehicles except $V_0$. Since the intrinsic style labels of all vehicles other than $V_0$ and $V_1$ remain identical across runs, any behavioral differences stem entirely from the propagation of inter-vehicle interactions.

Table III demonstrates that DIWM achieves both physically valid style diversity and effective multi-vehicle propagation, outperforming all baselines on both propagation rates and PVSDR. VBD produces the largest separation at 6.45 m yet zero downstream propagation, while ProSim generates larger native separation with limited $V_2$ propagation and 16.0% PVSDR after physical screening. Conversely, CtRL-Sim-SD collapses to negligible separation without meaningful style differentiation or follower responses. Rather than amplifying isolated divergence, DIWM maintains a moderate 1.36 m separation that reliably transmits $V_1$ style changes to trailing vehicles while remaining physically feasible. Effective counterfactual interaction reasoning thus hinges on realistic, physically valid style diversity that propagates through the interaction chain rather than exaggerated single-vehicle deviations.

To evaluate whether the model’s responses under factual rollouts statistically conform to real human driving behavior, this paper selects four typical interaction categories (200 held-out real events each for car-following, braking, lane-changing, and merging, disjoint from the development pool) based on the Waymo Open Motion Dataset, and conducts rollout evaluation experiments under the same observed interaction scenarios. The experiments fix a 2-second historical trajectory as input, withhold the following vehicle’s logged future trajectory from model input, and employ each model to dynamically infer the response behavior of the following vehicle under the reconstructed factual scenario.

Table IV compares the distribution of factual rollouts with the logged events of each interaction type. DIWM achieves the lowest $MMD^2$ in every category, roughly halving the discrepancy of the strongest baseline (CtRL-Sim-SD) in lane changing and merging, and reducing it by 17 times in braking. Randomizing the three teacher styles in Multi-style IDM+MOBIL does not close this gap: relative to single-style IDM+MOBIL, it yields only minor gains in following and lane changing, no improvement in braking, and worse merging (0.1484 vs. 0.1371), remaining 53× further from real data than DIWM for following, 38× for braking, 4× for lane changing, and 82× for merging. Randomly sampling rule-based parameters therefore widens kinematic spread without reproducing context-dependent multi-agent interactions, showing that DIWM’s distributional fidelity comes from learned interactive dynamics rather than parameter heterogeneity alone.

To verify event-level fidelity beyond distributional alignment, Table V evaluates teacher-independent accuracy against logged human follower trajectories on the same 800 events. DIWM achieves the best performance across all kinematic, spacing, timing, and recall metrics, significantly outperforming the strongest baseline, CtRL-Sim-SD (paired ADE difference −0.41 m, 95% confidence interval (CI) [−0.56, −0.26]). Relative to IDM+MOBIL, DIWM halves follower ADE and cuts missed reactions by over two-thirds (7.3% vs. 23.2%), demonstrating that it learns genuine human interactive dynamics rather than distilling its rule-based teacher. The sole trade-off is a higher false-onset rate. However, the learned and IDM+MOBIL baselines suppress false alarms mainly through under-reaction—missing 23.2%–47.3% of real responses—whereas DIWM eliminates 15.9%–40.0% of missed reactions at the cost of only 2.7%–6.1% of extra false onsets.

### *2) Comparison of Physical Compliance of Diverse Behavioral Interaction Responses*

Precise inference of trajectory collision outcomes by world models is key to optimizing autonomous driving algorithms. However, the low collision rates reported by generative simulation systems may not stem from superior interaction modeling capabilities, but rather from creating a “false-safe” illusion through “surrounding vehicles ignoring interventions” or “generating movements that transcend real-world physical limits (such as deceleration values exceeding physical boundaries).” To this end, this paper constructs a controlled experiment and collision attribution diagnostic framework to comprehensively evaluate the physical compliance of models in multi-vehicle interaction responses. Relying on a pre-registered 200-scenario subset of the held-out pool (143 continuous-braking and 57 cut-in scenarios), the experiment imposes a single counterfactual reversal change on the ego vehicle’s future behavior across 4 preset severity levels for each scenario (800 scenario-level outcomes per deterministic system), driving the world model to infer the evolution trajectories of all environmental vehicles. On this basis, the system benchmarks six world prediction mechanisms: DIWM, ProSim, CtRL-Sim-SD, VBD-variant, the rule-based

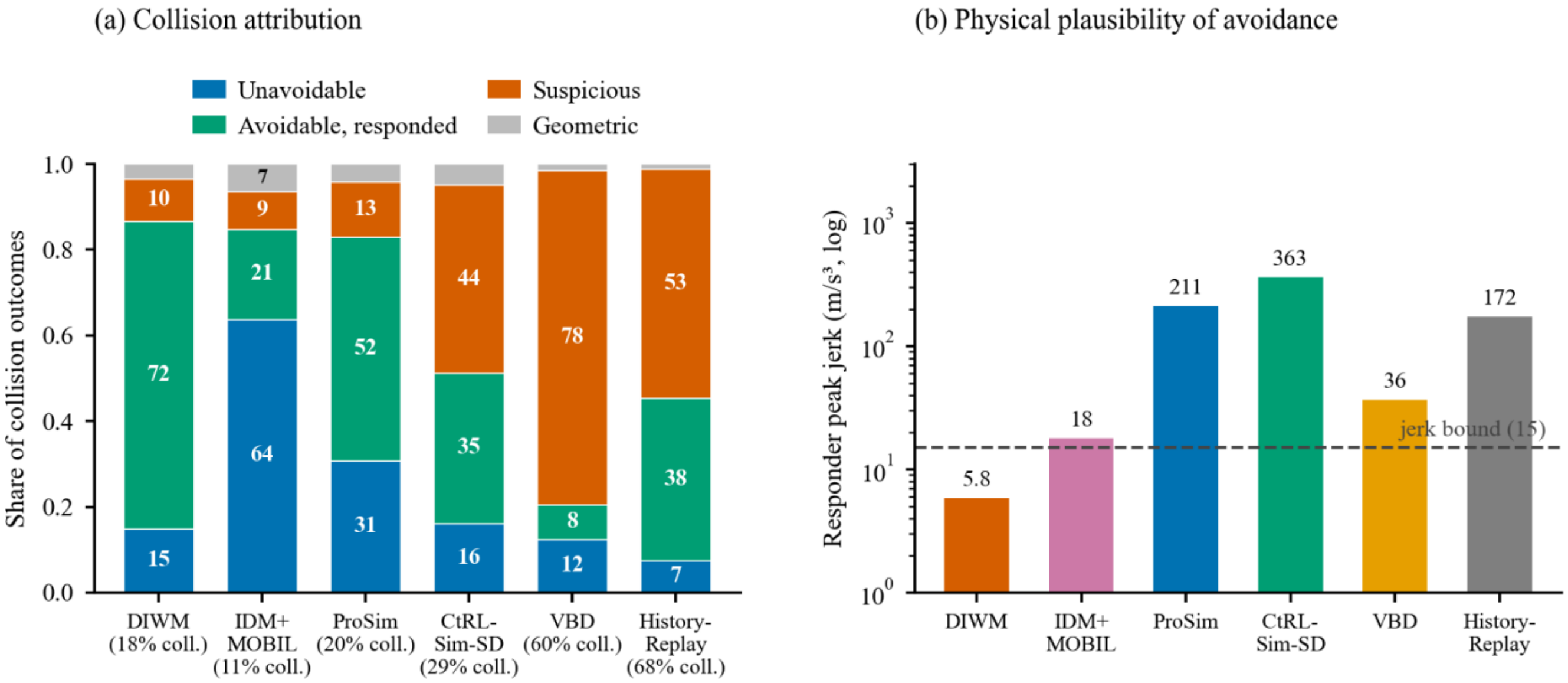

**Fig. 4.** Collision attribution and physical plausibility of avoidance.

IDM+MOBIL, and History-Replay (where surrounding vehicles merely follow historical logs without reacting to interventions).

To objectively determine the causes of collisions and isolate model logic flaws, this paper introduces an “Independent Bounded-control Feasibility Analyzer.” This analyzer deeply integrates emergency braking reachability, a minimum deceleration avoidance planner, and bounded lateral avoidance, while incorporating a 0.5-second human perception delay after hazard awareness to rigorously compute the vehicle’s risk avoidance boundary under physical limits. Based on vehicle spatial positions and varying degrees of counterfactual ego trajectories, the test outcomes are strictly categorized into four classes: unavoidable collisions that are forced under physical limits (Unavoidable); avoidable-but-responded collisions that were physically avoidable but resulted in reasonable residual risk due to insufficient braking force or timing (Avoidable-but-responded); suspicious collisions where ample physical time existed to avoid the crash yet the model failed to react or diverged due to evolution errors (Suspicious); and shallow geometric overlaps attributable to bounding-box approximation resolution errors (Geometric).

Fig. 4(a) compares collision outcomes across models. DIWM records an 18% total collision rate, with only 10% of its collisions classified as suspicious due to unphysical interaction logic. By contrast, the suspicious share of collision outcomes rises to 13% for ProSim and reaches 44%, 53%, and 78% for CtRL-Sim-SD, History-Replay, and VBD, respectively, reflecting their limited ability to infer interactive responses. Fig. 4(b) further evaluates the kinematic feasibility of avoidance maneuvers by plotting the peak jerk of responding vehicles on a logarithmic scale. DIWM is the only model that stays within the 15 $m/s^3$ physical jerk bound, maintaining a peak jerk of 5.8 $m/s^3$ and a false-safe rate of 0.00. Conversely, IDM+MOBIL and VBD-variant exceed the physical threshold at 18 $m/s^3$ and 36 $m/s^3$, whereas History-Replay, ProSim, and CtRL-Sim-SD reach 172 $m/s^3$, 211 $m/s^3$, and 363 $m/s^3$, surpassing the limit by more than an order of magnitude. These results indicate that baseline models frequently avoid collisions via kinematically infeasible trajectories that produce false-safe rollouts, whereas DIWM achieves responsive multi-agent interaction while strictly respecting physical constraints.

## *D. Closed-Loop Testing: Diverse Interactions Reveal Planner Defects*

We evaluate whether style-diverse traffic exposes planner defects missed by single-style simulators in closed-loop rollouts. The ego vehicle ($V_0$ of the frozen model) replans and executes $0.5\,\mathrm{s}$ segments over $5\,\mathrm{s}$ episodes without querying DIWM; deterministic, causal re-runs from the initial state with the executed prefix bound past trajectory drift to at most $0.002\,\mathrm{m}$. Counting only verified ego collisions (excluding suspicious events), we test braking (500 chains: uniform, IDM, or late-hard braking before a static obstacle) and cut-in (195 scenarios: lane change ahead of $V_1$ within $5\,\mathrm{s}$ via immediate execution, a gap criterion, or trajectory selection under constant-velocity or IDM+MOBIL predictions). Surrounding traffic sweeps six compositions of conservative, normal, and aggressive styles—All-C, $\frac{1}{2}\mathrm{C}+\frac{1}{2}\mathrm{N}$, All-N, $\frac{1}{2}\mathrm{N}+\frac{1}{2}\mathrm{A}$, All-A, and a uniform mixture (three seeds per mixture)—against All-N DIWM, homogeneous Waymax IDM, and Multi-style Waymax IDM (MS-IDM, which applies teacher style parameters across the six compositions to isolate style diversity from learned responses).

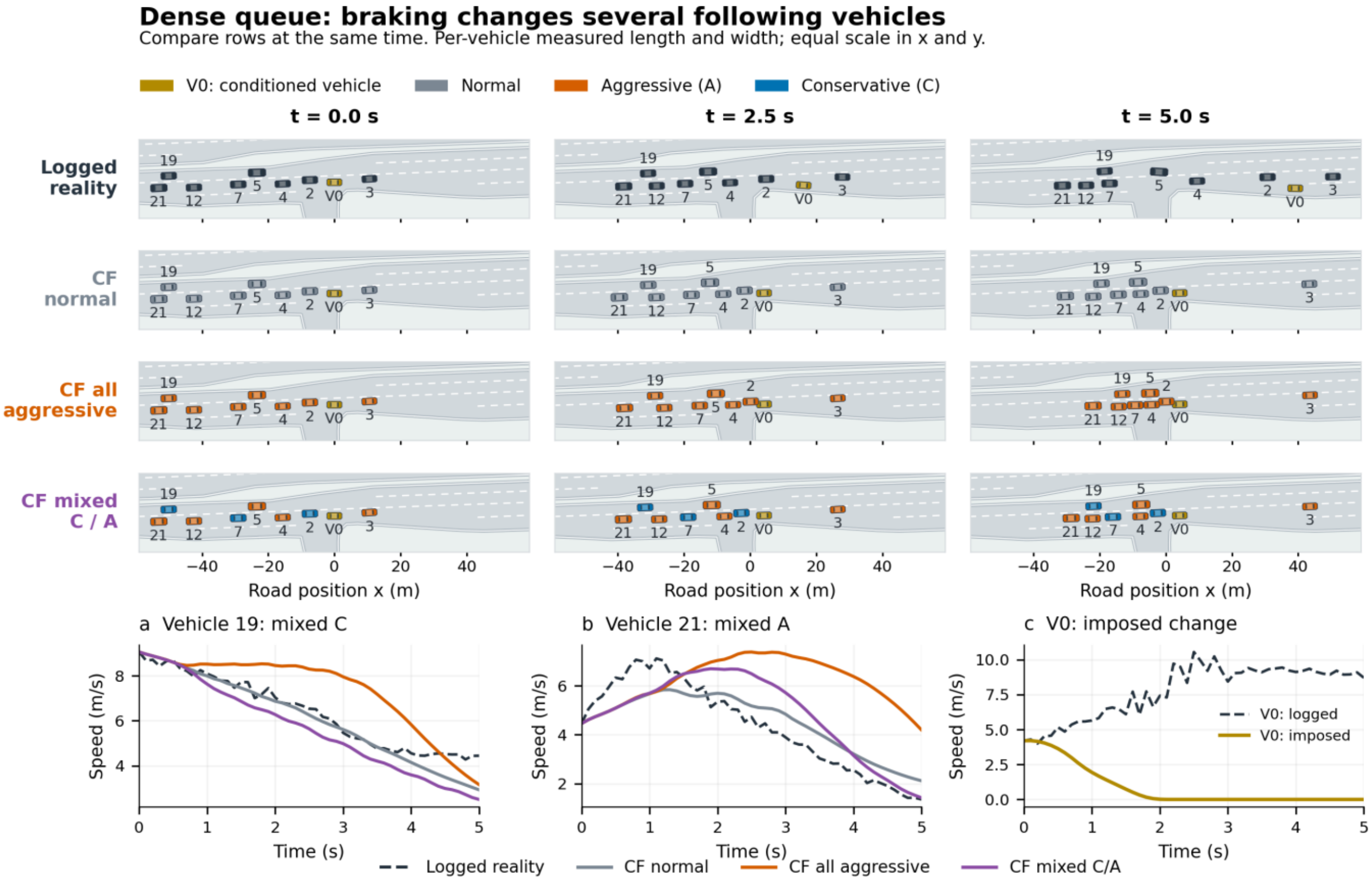

**Fig. 5.** Dense multi-vehicle braking interaction.

In Table VI, style-diverse DIWM traffic uncovers 1.7–2.9 times as many braking defects as All-N DIWM (76, 81, and 270 vs. 40, 49, and 93), with 40–66% occurring exclusively in non-Normal compositions. A single All-A rollout already exposes 66, 74, and 256 defects, confirming that these gains arise from style diversity rather than multi-seed sampling. Cut-in defects similarly increase from 46 to 56 for the immediate lane-change planner and from 6–7 to 10–11 for the conservative planners.

Higher defect counts in MS-IDM reflect rule-based artifacts rather than valid stress-testing. Although MS-IDM triggers more braking collisions on the uniform and IDM planners (164 and 158 vs. 76 and 81), this inflation stems from history-blind parameter overrides that ignore past trajectories—yielding $38–53 \times$ higher distributional error (Table IV). Consequently, MS-IDM defects jump abruptly from 8–9 (All-N) to 158–195 once aggressive settings activate, failing to separate braking policies (158–195) while missing 162 late-hard braking failures caught exclusively by DIWM. DIWM instead conditions responses on trajectory history: defect counts scale smoothly with aggressive traffic share and clearly distinguish safer braking (76–81) from late-hard braking (270). In cut-ins, every MS-IDM collision coincides with Waymax IDM’s path-overlap heuristic saturating at the $8\,\mathrm{m/s^2}$ braking limit; removing these artifacts leaves zero valid cut-in defects for MS-IDM, versus 10–56 for DIWM. Overall, closed-loop testing confirms that history-grounded interaction diversity exposes planner vulnerabilities invisible to single-style worlds without sacrificing behavioral realism.

TABLE VI
PLANNER DEFECTS FOUND IN CLOSED LOOP

| Task: planner | Waymax IDM | MS-IDM All N | MS-IDM all styles | DIWM All N | DIWM all styles | DIWM only via diversity |
| --- | --- | --- | --- | --- | --- | --- |
| Braking: uniform | 5 | 9 | 164 | 40 | **76** | 36 |
| Braking: IDM-obstacle | 6 | 8 | 158 | 49 | **81** | 32 |
| Braking: late-hard | 4 | 9 | 195 | 93 | **270** | 177 |
| Cut-in: always | 15 | 21 | 50 | 46 | **56** | 10 |
| Cut-in: gap rule | 3 | 2 | 10 | 7 | **10** | 3 |
| Cut-in: pred.-CV | 0 | 1 | 6 | 6 | **11** | 5 |
| Cut-in: pred.-IDM | 0 | 0 | 6 | 6 | **10** | 4 |

Fig. 5 illustrates the propagation in a dense car-following scenario. The source vehicle’s logged acceleration is replaced by an emergency brake, and the same initial configuration is rolled out with all vehicles Normal, all aggressive, and a conservative–aggressive mixture. Under the aggressive assignment, the deceleration cascades more sharply and the following vehicles compress more tightly, and collisions appear that are absent in the Normal and mixed-style worlds.

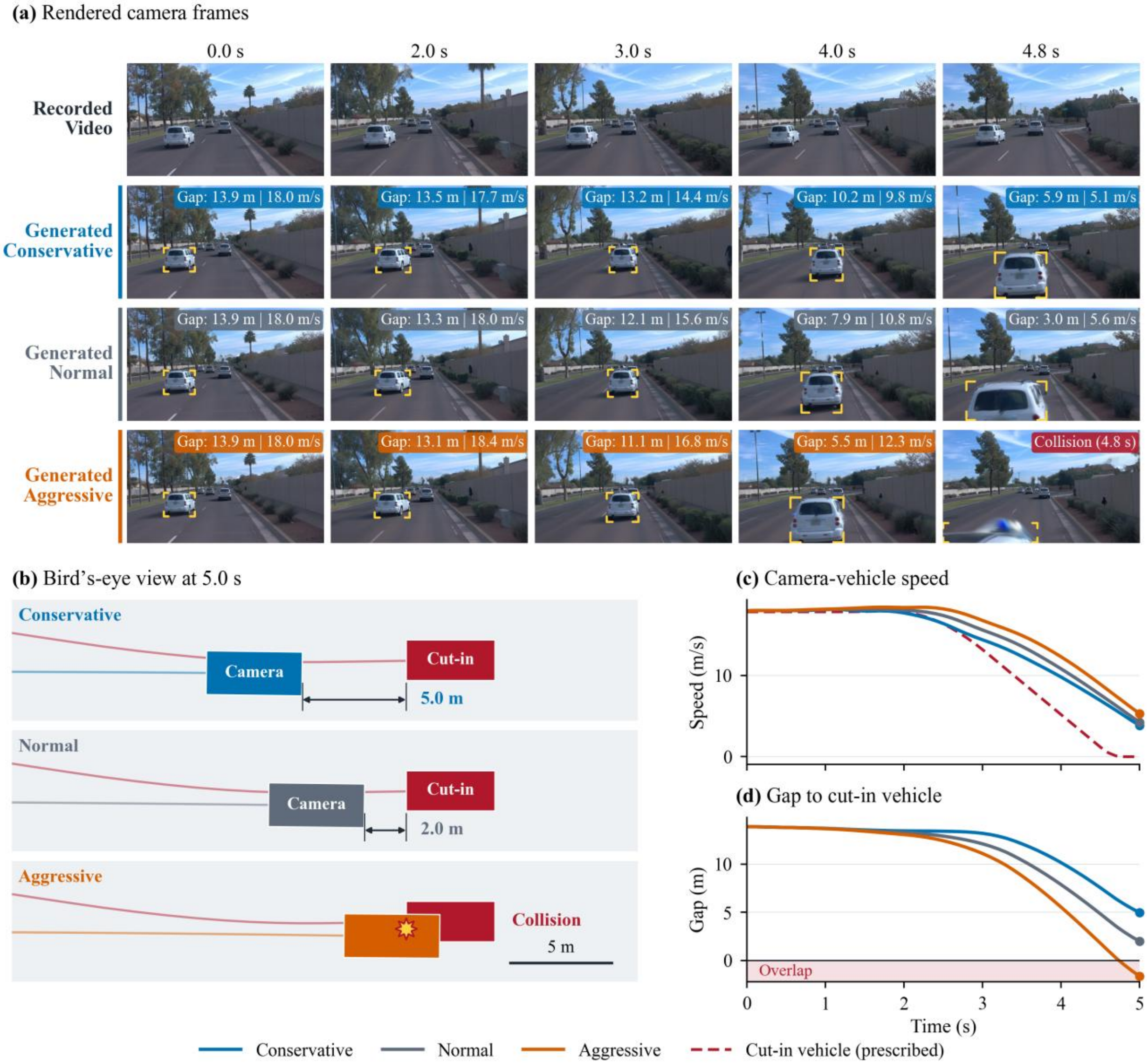

**Fig. 6.** Counterfactual world interaction outcomes inferred by the DIWM under different styles, where an adjacent vehicle cuts into the camera (ego) vehicle’s lane and brakes to a stop.

## *E. Final Counterfactual Video Generation and Visual Consistency Verification*

We evaluate video quality and geometric faithfulness across 23 completed scenarios (11 braking, 7 cut-in, and 5 merge), yielding 92 fifty-frame rollouts at $960 \times 640$ (one factual replay and three counterfactual styles per scenario). NeoVerse achieves high visual realism and strong temporal coherence across counterfactual viewpoints (Table VII). Although raw 3DGS exhibits slightly lower pixel distances on the factual branch due to direct overfitting on the recorded camera views, NeoVerse avoids novel-view rendering artifacts while maintaining comparable perceptual fidelity and smooth frame-to-frame stability (consecutive-frame CLIP similarity $\approx 0.99$; flow-warped normalized RGB $L_1$ error of $0.0077$ vs. $0.0051$ for 3DGS). More importantly, diffusion refinement introduces neither visual hallucinations nor trajectory drift under counterfactual motion. Evaluated with a frozen YOLOv8x-seg detector across all 92 rollouts, NeoVerse outperforms raw 3DGS on every trajectory–mask alignment metric—achieving higher mIoU, lower center error, and higher vehicle recall (Table VII). Thus, generative refinement improves appearance synthesis in unseen viewpoints while strictly preserving the planned scenario geometry and multi-agent kinematics.

TABLE VII
TRAJECTORY–VIDEO ALIGNMENT AND REFERENCE VIDEO QUALITY

| Video | mIoU ↑ | Center error (px) ↓ | Recall (%) ↑ | LPIPS ↓ | FID ↓ | FVD ↓ |
| --- | --- | --- | --- | --- | --- | --- |
| 3DGS | 0.642 | 12.42 | 78.1 | 0.284 | 32.5 | 477.1 |
| NeoVerse | 0.647 | 12.19 | 79.0 | 0.297 | 34.7 | 531.9 |

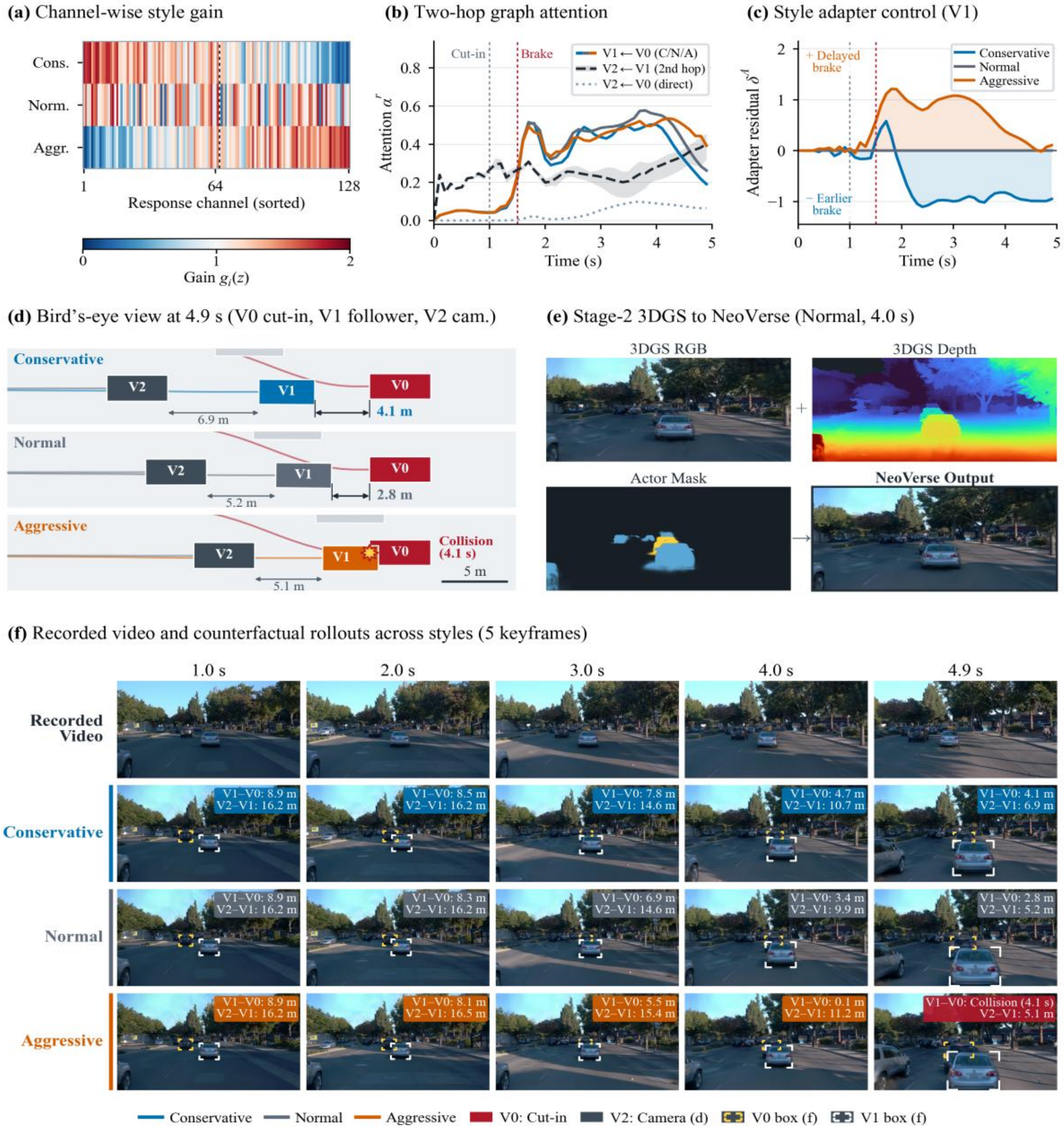

**Fig. 7.** Causal style propagation in DIWM on a three-vehicle cut-in scene. (a) Learned 128-channel style gain $g_i(z)$, sorted by Conservative-minus-Aggressive contrast. (b) Dynamic response-pathway attention $\alpha^r$ showing first-hop $V_1 \leftarrow V_0$ curves across styles, the second-hop $V_2 \leftarrow V_1$ mean dashed curve with its Conservative–Aggressive band, and the direct $V_2 \leftarrow V_0$ dotted curve. Vertical dashed lines mark cut-in and braking onset. (c) Style Adapter longitudinal residual $\delta^A$ on $V_1$ across styles. (d) Bird’s-eye view at 4.9 s comparing vehicle positions and spacing, with $V_1$ colored by style. (e) Stage-2 Street Gaussians buffers fed into NeoVerse for Normal at 4.0 s. (f) Five-keyframe camera rollouts from 1.0 s to 4.9 s comparing the recorded clip with counterfactual outputs, with yellow and white brackets marking $V_0$ and $V_1$.

As shown in Fig. 6, under identical initial conditions, we counterfactually alter the front-left vehicle traveling at a constant speed in the recorded video to abruptly change lanes, cut in ahead of the ego vehicle, and brake to a stop, verifying the model’s ability to infer future behaviors and world states of the affected vehicle across different driving styles. In Fig. 6(a), the conservative style decelerates earliest and maintains a 5.0 m gap at 5.0 s. The normal style decelerates moderately, stopping with the gap narrowed to 2.0 m at 5.0 s. The aggressive style accelerates slightly at 2.0 s and delays braking, resulting in a collision at 4.8 s. Together, the rendered frames in panel a, the bird’s-eye views at 5.0 s in panel b, and the speed and gap curves in panels c and d show that under the same counterfactual maneuver, our model generates style-distinct future interaction outcomes whose quantitative states align with the visual renderings.

Fig. 7 tests whether latent driving styles propagate causally to camera pixels in a three-vehicle cut-in chain. Between 1.0 s and 2.6 s, $V_0$ cuts in ahead of $V_1$ and brakes at 8 $m/s^2$ from 1.5 s, while camera vehicle $V_2$ follows behind $V_1$. In Stage 1,

TABLE VIII
CORE ABLATIONS AFTER MATCHED SIX-EPOCH RECOVERY

| Variant | No-op (m) ↓ | Affected effect err. (m) ↓ | Propagated effect err. (m) ↓ | Style-contrast err. (m) ↓ | Neighbor coverage (%) ↑ |
| --- | --- | --- | --- | --- | --- |
| Full DIWM | 0.000 | 0.814 | 0.672 | 0.630 | 81.00 |
| w/o Paired Response Residual | 1.680 | 2.131 | 1.909 | 0.928 | 73.88 |
| w/o Recursive State Feedback | 0.000 | 0.947 | 0.853 | 0.785 | 0.00 |
| w/o Gated Scalar Adapter | 0.000 | 0.819 | 0.672 | 0.645 | 81.10 |

Fig. 7(a) shows that the 128-channel style gain $g_i(z)$ spans 0.09 to 1.89 and splits sharply at channel 64. Conservative amplifies channels 1–64, Aggressive amplifies channels 65–128 with a maximum contrast of 1.71, and Normal stays balanced. In Fig. 7(b), after braking onset, first-hop attention $\alpha^r(V_1 \leftarrow V_0)$ rises from 0.001 to 0.51–0.58 across styles, and second-hop attention $\alpha^r(V_2 \leftarrow V_1)$ reaches 0.32–0.46 by 4.9 s. By contrast, direct attention $\alpha^r(V_2 \leftarrow V_0)$ remains at or below 0.15, confirming sequential propagation through $V_1$ rather than a direct jump from $V_0$ to $V_2$. Accordingly, Fig. 7(c) shows that $V_1$’s Style Adapter residual $\delta^A$ remains zero under Normal, peaks at $+1.21$ under Aggressive to delay braking, and drops to $-1.11$ under Conservative after a brief positive swing near braking onset to brake earlier. In the 4.9 s bird’s-eye view of Fig. 7(d), $V_1$ stops 4.1 m behind $V_0$ under Conservative and 2.8 m behind under Normal, whereas Aggressive triggers a collision at 4.1 s. Meanwhile, the $V_2$–$V_1$ gap narrows from 6.9 m under Conservative to 5.2 m under Normal and 5.1 m under Aggressive.

In Stage 2, Street Gaussians feeds trajectory-locked RGB, depth, and actor-mask buffers into NeoVerse, shown for Normal at 4.0 s in Fig. 7(e). Compared with the recorded clip without a cut-in, Fig. 7(f) shows that all three rollouts share identical 1.0 s spacing, with 8.9 m between $V_1$ and $V_0$ and 16.2 m between $V_2$ and $V_1$, before diverging. By 4.9 s, the closer $V_2$–$V_1$ spacing makes $V_1$ inside the white box visibly larger under Normal and Aggressive than under Conservative. Under Aggressive, $V_0$ inside the yellow box sits directly ahead of $V_1$ with a 0.1 m gap at 4.0 s, so $V_1$ occludes the 4.1 s bumper collision from $V_2$’s camera view. Overall, latent style shifts propagate along the multi-agent causal chain, produce distinct safety outcomes, and render into videos with consistent perspective and occlusion.

These visual results demonstrate that DIWM successfully bridges explainable interaction trajectory prediction, geometric rendering, and diffusion video generation, providing an autonomous driving simulation testbed characterized by both behavioral heterogeneity and visual traceability.

### *F. Ablation Studies*

Table VIII isolates the individual contributions of the paired response residual (Section III-B.3, (15)), recursive state feedback (Section III-B.4, (19)), and gated scalar adapter (Section III-B.3, (14)) after matched six-epoch recovery. Removing the paired response residual increases the no-op displacement error from 0.000 m to 1.680 m and more than doubles the affected and propagated effect errors to 2.131 m and 1.909 m, respectively, while degrading the style-contrast error to 0.928 m. Thus, the paired response residual is required to ensure that predicted trajectory divergence stems strictly from counterfactual interventions rather than baseline drift. Removing recursive state feedback preserves exact no-op alignment at 0.000 m but reduces neighbor coverage from 81.00% to 0.00% and increases propagated and affected effect errors to 0.853 m and 0.947 m. By contrast, removing the gated scalar adapter yields nearly identical aggregate metrics to Full DIWM, maintaining 0.000 m no-op error, 0.672 m propagated effect error, and 81.10% neighbor coverage with negligible changes in affected effect error and style-contrast error. These results indicate that the three modules serve distinct structural, propagation, and modulation functions rather than acting interchangeably.

TABLE IX
LOCALITY COSTS OF THE SAME RECOVERED VARIANTS

| Variant | Precision (%) ↑ | False response (%) ↓ | Weak-style spread (m) ↓ |
| --- | --- | --- | --- |
| Full DIWM | 77.08 | 9.37 | 0.035 |
| w/o Paired Response Residual | 29.78 | 73.18 | 0.130 |
| w/o Recursive State Feedback | 73.40 | 10.11 | 0.044 |
| w/o Gated Scalar Adapter | 76.82 | 9.58 | 0.097 |

Table IX evaluates the spatial locality of the same recovered variants, revealing trade-offs not captured by the aggregate error metrics in Table VIII. Without the paired response residual, spatial locality deteriorates sharply: response precision drops from 77.08% to 29.78%, the false response rate rises from 9.37% to 73.18%, and weak-style spread increases from 0.035 m to 0.130 m. Removing recursive state feedback incurs a much smaller locality penalty, reducing precision to 73.40% and slightly increasing the false response rate to 10.11% and weak-style spread to 0.044 m. Notably, while the variant without the gated scalar adapter matches Full DIWM in Table VIII and retains comparable precision at 76.82% and false response rate at 9.58%, its weak-style spread increases nearly threefold from 0.035 m to 0.097 m. Overall, the ablation patterns are asymmetric: the paired response residual and recursive state feedback maintain counterfactual invariance and multi-agent propagation, whereas the gated scalar adapter specifically limits spatial spillover under weak-style perturbations without compromising response precision.

## V. DISCUSSION AND CONCLUSION

In conclusion, this paper introduces the DIWM to resolve the interaction diversity distortion induced by homogeneous prediction assumptions in autonomous driving world models. By leveraging a paired recursive architecture, a dual-pathway spatiotemporal interaction network, and a compositional style modulation module, DIWM enables controllable heterogeneous behavior propagation while strictly preserving non-intervention factual consistency. Comprehensive evaluations on the Waymo Open Motion Dataset demonstrate that DIWM achieves superior trajectory fidelity, high chain propagation success rates, and strict physical compliance, effectively eliminating false-safe illusions. Furthermore, by coupling trajectory rollouts with 3D Gaussian splatting and video diffusion, DIWM establishes an end-to-end traceable synthesis pipeline from microscopic dynamics to high-dimensional visual observations. Future work will focus on semantic style calibration using real driving preferences, extending to multi-source concurrent interventions, and enhancing real-world generalization.

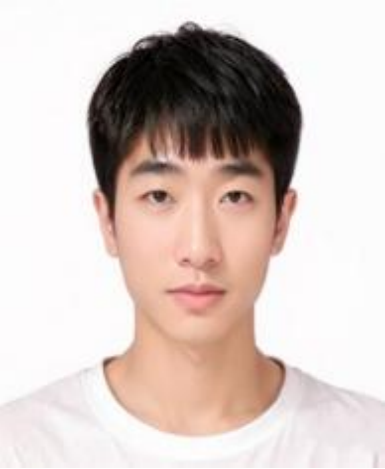

**Jipu Li** received a bachelor’s degree in Marine Engineering and a master’s degree in Transportation Engineering from Wuhan University of Technology in 2020 and 2023, respectively. He is currently pursuing the Ph.D. degree in the Department of Environment, Land and Infrastructure Engineering, Politecnico di Torino, Italy. His current research interests include traffic safety and transportation planning.

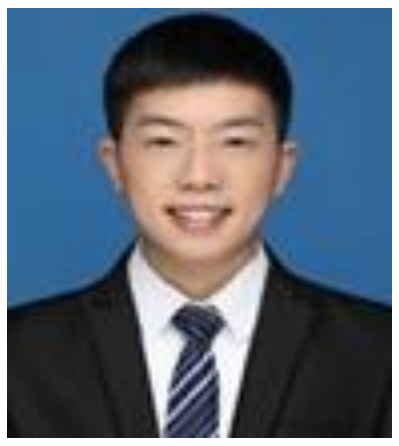

**Shan Tian** received bachelor’s and master’s degrees in civil engineering from Hunan University in 2017 and 2020, respectively. He is currently pursuing the Ph.D. degree in traffic and transportation engineering from Central South University, Changsha, China. His current research interests include traffic safety, cooperative driving, and world models.

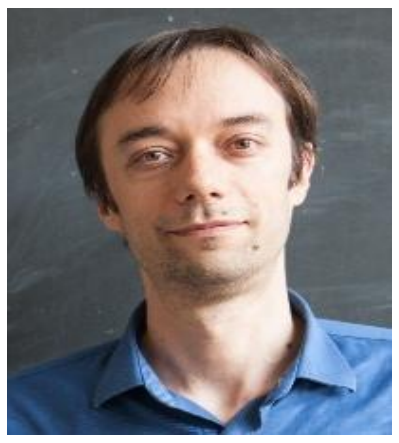

**Marco Diana** is a full professor of transport engineering and planning at Politecnico di Torino (Italy), specializing in the analysis of innovative mobility services, transport-related behaviors and multimodality issues. He has 25 years of international research experience in this field, carried out in different research institutions both in Europe and overseas. He coordinated or participated in several European projects dealing with those topics. He is the author of about 70 publications, many of which were published in outstanding scholarly journals.

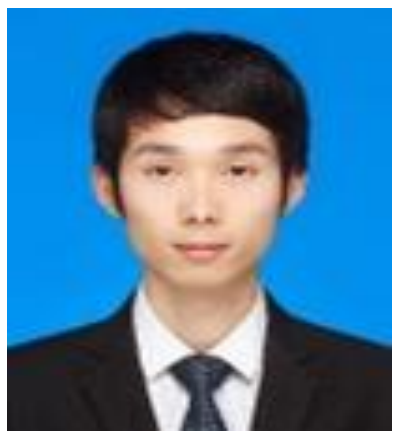

**Ye Li** received the B.Eng. and Ph.D. degrees in transportation planning and management from Southeast University, Nanjing, China, in 2014 and 2019, respectively. He is currently with the School of Traffic and Transportation Engineering, Central South University, Changsha, China, as a professor. His research interests include traffic safety and intelligent transportation systems.

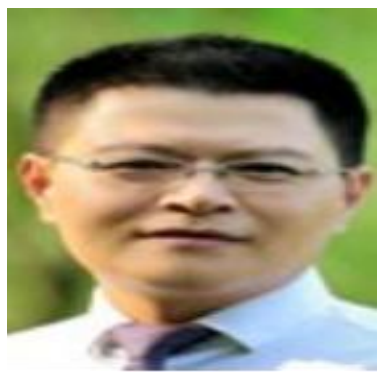

**Helai Huang** received the Ph.D. degree from the National University of Singapore, Singapore, in 2008. He is the Editor-in-Chief of Accident Analysis & Prevention. He is a Highly Cited Researcher, a National Leading Talent in Science and Technology Innovation under the “Ten Thousand Talents Program,” and an Elsevier Highly Cited Chinese Scholar, and has been named a Career-Long Top Global Scientist by Stanford University. His research interests include autonomous driving testing and driving safety.

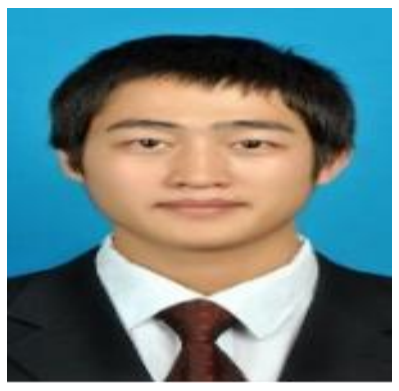

**Zhongbin Luo** received the M.S. degree in Traffic Engineering from Chang’an University, Xi'an, China, and is currently pursuing the Ph.D. degree in Computer Technology at Chongqing University, Chongqing, China. His research interests include smart transportation, vehicle-road collaboration, and autonomous driving.